%% file: tii-articles-template.tex
\documentclass[journal,twoside,web]{ieeecolor}
\usepackage{algorithm}
\usepackage{algpseudocode}
\usepackage{generic}
\usepackage{cite}
\usepackage{amsmath,amssymb,amsfonts}
\usepackage{graphicx}
\usepackage{textcomp}
\usepackage{booktabs}
\usepackage{multirow}
\usepackage{makecell}
\usepackage{array}
\usepackage{xcolor}
\usepackage{colortbl}
\def\BibTeX{{\rm B\kern-.05em{\sc i\kern-.025em b}\kern-.08em
    T\kern-.1667em\lower.7ex\hbox{E}\kern-.125emX}}
\definecolor{algblue}{RGB}{0,90,180}
\begin{document}
\title{SG-Drift: Training-Time Action Refinement for One-Step Visuomotor Policies}

\author{
Lang Gao\textsuperscript{1,$\dagger$},
Jiaying Tang\textsuperscript{1,$\dagger$},
Jin Wang\textsuperscript{1,*},
Siao Liu\textsuperscript{1,*},
Yuhui Duan\textsuperscript{1},
Wei Gao\textsuperscript{2}
\\[4pt]
{\normalsize\textsuperscript{1}School of Future Science and Engineering, Soochow University}
\\
{\normalsize\textsuperscript{2}UnoMove}
\thanks{$\dagger$ Equal contribution.}
\thanks{* Corresponding authors.}
\thanks{This work has been submitted to the IEEE
for possible publication. Copyright may be transferred
without notice, after which this version may no
longer be accessible.}
}

\maketitle

\maketitle
\input{chapters/abstract}
\input{chapters/introduction}
\input{chapters/related_work}
\input{chapters/preliminary}
\input{chapters/method}
\input{chapters/experiments}
\input{chapters/real_world}
\input{chapters/conclusion}
\bibliographystyle{IEEEtran}
\bibliography{reference}
\end{document}

%% file: chapters/abstract.tex
\begin{abstract}

Despite recent advances in generative modeling,
 learning an efficient visuomotor policy remains challenging. 
  Diffusion-based policies model multimodal action distributions but typically rely on iterative denoising,
while flow- and consistency-based methods reduce action
generation to one or a few steps, leaving limited scope
for action refinement at inference. Moreover, existing semantic-rich
 visual representations do not reliably preserve the geometric cues required for robotic manipulation. To address these,  we propose Semantic-Geometric
Drifting Policy (SG-Drift), a visuomotor imitation learning
framework that combines
semantic-geometric visual conditioning with training-time
action refinement for one-step generation.
During training, SG-Drift constructs an observation-local drifting field using attraction toward the paired expert and interactions among generated action particles.
A distance-aware gate adjusts particle interaction kernels
according to proximity to the expert target.
The resulting drifted targets supervise a direct noise-to-trajectory mapping,  incorporating refinement into training without iterative updates at inference.
In addition, we introduce a semantic-geometric fusion module (SGF) that integrates semantic-rich DINOv3 features with geometry-aware cues extracted 
by Depth Anything 3 from RGB observations, 
providing spatially enhanced RGB conditioning without explicit 3D inputs.
Experiments on ten simulated tasks show that SG-Drift achieves the highest average success rate on RoboTwin and Meta-World, outperforming all baselines by at least 10.50 and 7.83 percentage points, respectively.
Real-world experiments on four manipulation tasks using 
the AgiBot G01 robot  demonstrate the effectiveness of SG-Drift across grasping, placement, insertion, and hanging.
\end{abstract}

%% file: chapters/introduction.tex
\section{Introduction}

Visuomotor imitation learning enables robots to acquire manipulation skills from expert demonstrations by mapping visual observations and proprioceptive states to action sequences~\cite{zhou2024imitating, ke2026surface, wang2026edil, jin2026umibench}. Since the same observation can admit multiple valid actions, learning such policies requires capturing multimodal action distributions. Recent advances in generative modeling have enabled expressive modeling of these conditional distributions~\cite{peebles2023scalable,lipman2023flow,Zhao-RSS-23,chi2023diffusion,Zhang2025FlowPolicy}. Among these methods, diffusion-based policies~\cite{chi2023diffusion,liang2026double,
wei2026hierarchically} use iterative denoising to generate temporally coherent actions, demonstrating great performance across diverse manipulation tasks.

\begin{figure}[!t]
    \centering
    \includegraphics[width=\columnwidth]{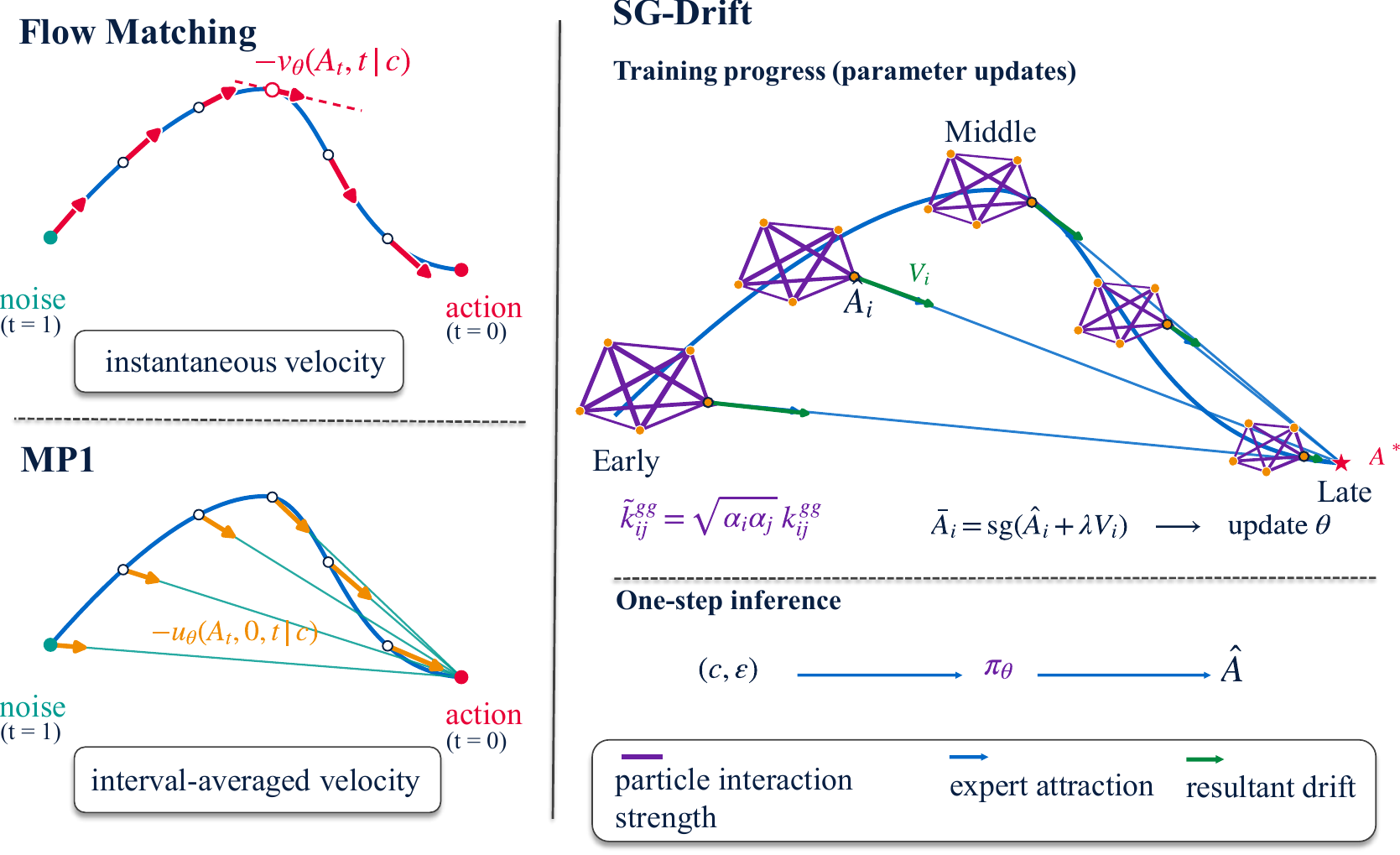}
    \vspace{-17pt}
    \caption{Schematic comparison of action-generation mechanisms. Conventional flow-based policies model instantaneous velocity, whereas MP1 learns interval-averaged velocity. SG-Drift constructs refinement targets through expert attraction and distance-gated particle interactions during training, enabling one-step action generation at inference.}
    \label{fig:action_drifting_teaser}
    \vspace{-10pt}
\end{figure}

Despite their effectiveness, diffusion-based policies require repeated network evaluations for action generation, introducing substantial computational latency. To accelerate generation, flow-based methods such as AdaFlow~\cite{NEURIPS2024_fa9cfdb4} and FlowPolicy~\cite{Zhang2025FlowPolicy} learn transport dynamics from noise to actions with fewer sampling steps. MP1~\cite{sheng2025mp1} further adopts the interval-averaged velocity formulation of MeanFlow~\cite{geng2025meanflow}, enabling generation in a single forward pass. The left panels of Fig.~\ref{fig:action_drifting_teaser} compare instantaneous and interval-averaged velocity formulations for action generation.
Nevertheless, one- or few-step generation leaves limited scope for correcting prediction errors at inference~\cite{pan2026much}, placing greater demands on action refinement during training. Yet, existing methods lack an explicit mechanism for constructing refinement targets from discrepancies between generated and expert action distributions.

Drifting Models~\cite{deng2026drifting} provide a promising direction for one-step generation by shifting distribution evolution from inference sampling to training-time optimization. Instead of iteratively refining noisy samples, they construct a training-time drifting field that combines attraction toward data-supported regions with repulsion among generated particles. This attraction--repulsion mechanism guides generated samples toward the data distribution while preventing excessive particle concentration. The resulting refined targets supervise the generator, incorporating sample refinement into parameter learning and enabling diverse generation in a single forward pass. Such a formulation is particularly appealing for robot imitation learning, where policies need to model diverse expert demonstrations while preserving temporal consistency.

However, \textit{applying this formulation to visuomotor imitation learning raises two design challenges}. \textbf{First}, action refinement must respect observation-specific action distributions and the precision required for manipulation. Global particle interactions introduce coupling between actions associated with different observations, while persistent repulsion continues to perturb candidate actions near the paired expert trajectory. \textbf{Second}, effective refinement requires visual conditioning that captures manipulation-relevant spatial relationships~\cite{zhang2023sgr,ze2024dp3}. Encoders pretrained on 2D images, such as DINOv3~\cite{simeoni2025dinov3}, provide rich visual representations, but their pretraining does not explicitly target the fine-grained geometric relationships required for precise manipulation.

To address these challenges, we propose Semantic-Geometric Drifting Policy (SG-Drift), a one-step visuomotor policy that combines informative visual conditioning with training-time action refinement. As illustrated in the right panel of Fig.~\ref{fig:action_drifting_teaser}, the \textbf{Kernel-Gated Drifting Generator} (KDG) constructs a local drifting field for each observation,
using attraction toward the paired expert sequence and
interactions among candidates. A distance-aware gate modulates the interaction kernels according to proximity to the paired expert trajectory. To supply both semantic and spatial information for this observation-conditioned process, we develop the \textbf{Semantic-Geometric Fusion} (SGF) strategy which integrates DINOv3 features~\cite{simeoni2025dinov3} with geometric cues from Depth Anything 3~\cite{lin2026depth}. The fused representation provides geometry-aware conditioning directly from RGB observations, without measured depth or explicit point-cloud inputs. Conditioned on this representation, KDG learns a direct noise-to-action mapping from the drifted targets, retaining single-forward-pass generation at inference. 

We evaluate SG-Drift on ten simulated tasks across RoboTwin~\cite{mu2025robotwin} and Meta-World~\cite{yu2020metaworld}, together with four real-world manipulation tasks on the AgiBot G01 robot~\cite{wang2025genie}. Results demonstrate its effectiveness across simulated and real-world manipulation, while ablation studies validate its key designs. In summary, our main contributions are as follows:
\begin{enumerate}
    \item We propose Semantic-Geometric Drifting Policy (SG-Drift), a visuomotor imitation learning framework that combines semantic-geometric visual conditioning with training-time action refinement, enabling action generation in a single forward pass.
    \item We develop a Semantic-Geometric Fusion module that integrates semantic features with geometric priors to enrich visual conditioning from RGB observations. Furthermore, we design a Kernel-Gated Drifting Generator with a distance-aware gate that regulates observation-local particle interactions, supporting precise action refinement while preserving action diversity.
    \item Experiments on ten simulated and four real-world manipulation tasks demonstrate the effectiveness of SG-Drift, achieving the highest average success rate on both simulation benchmarks. Ablation studies further validate the contribution of each component.
\end{enumerate}

\indent The remainder of this paper is organized as follows.
Section II reviews related work.
Section III introduces the problem formulation and
preliminaries on generative drifting.
Section IV presents the proposed SG-Drift framework.
Sections V and VI report simulation and real-world
experimental results, respectively.
Finally, Section VII concludes the paper and
discusses future directions.

%% file: chapters/related_work.tex
\section{Related Work}
\subsection{Generative Policies for Robotic Manipulation}
Learning from diverse demonstrations requires policies to represent multiple valid behaviors without averaging them into ambiguous actions.
Energy-based and discrete-continuous formulations model
alternative action modes~\cite{Florence2022IBC,Shafiullah2022BeT}, while skill-based
approaches exploit structured action representations
~\cite{wang2026arp} and sequence-level
policies capture the temporal structure of manipulation~\cite{wang2026cmap}.
Representative approaches include the conditional variational formulation of ACT~\cite{Zhao-RSS-23} and the iterative denoising formulation of Diffusion Policy~\cite{chi2023diffusion}. For diffusion-based policies, expressive action modeling comes with repeated network evaluations, motivating two main routes toward efficient generation. Distillation transfers the behavior of a pretrained iterative generator into a few-step or one-step policy~\cite{prasad2024consistency,lu2024manicm,wang2025onedp}. Alternatively, flow-based formulations improve generation efficiency through adaptive sampling or consistency-constrained transport~\cite{NEURIPS2024_fa9cfdb4,Zhang2025FlowPolicy}, with MeanFlow-based policies learning interval-averaged velocities for one-step prediction~\cite{geng2025meanflow,sheng2025mp1}. Drifting Models~\cite{deng2026drifting} introduce a different training principle: sample interactions progressively refine the generated distribution through parameter updates, allowing inference to remain a single forward pass. Applying this principle to robot learning raises the question of how refinement should be guided under observation-dependent expert supervision. Implicit Drifting Policy~\cite{yang2026implicit} uses conditional expert geometry to shape a scalar potential objective. Our work instead constructs explicit observation-local refinement targets and regulates particle interactions according to expert proximity, focusing on the balance between action diversity and precise trajectory refinement.

\subsection{Visual Representations for Policy Learning}
Visual policy learning benefits from representations that transfer knowledge beyond the available robot demonstrations. Large-scale pretraining supplies such priors through masked image modeling and self-distillation~\cite{He_2022_CVPR,caron2021emerging,oquab2023dinov2,simeoni2025dinov3}, while robotics-oriented representation learning connects visual features more closely to interaction through human-video supervision, masked visual pretraining, and temporal value objectives~\cite{nair2022r3m,radosavovic2022mvp,ma2023vip}. For manipulation, however, visual observations must provide
task-relevant information~\cite{duan2026assessing} beyond
object identity, including spatial relationships that
determine feasible actions. This requirement motivates policies built on explicit geometric representations, including RGB-D voxel grids and point-cloud features~\cite{shridhar2023peract,ze2024dp3}. SGR~\cite{zhang2023sgr} further brings pretrained semantic features and 3D geometry into a shared representation, demonstrating the complementarity of the two
information sources. These approaches obtain spatial structure through depth observations or explicit 3D inputs. Geometry-pretrained image encoders provide another way to supply this information: Depth Anything 3~\cite{lin2026depth} learns spatially consistent geometry from RGB observations, making its features a source of geometric priors for visual control. Our SGF follows this direction by combining DINOv3 features with DA3-derived geometric cues, enriching the visual condition for action generation while retaining RGB-only observations.

%% file: chapters/preliminary.tex
\section{Preliminaries}
\label{sec:preliminaries}

\subsection{Problem Formulation}

We consider visuomotor imitation learning from an expert demonstration dataset
$\mathcal{D}=\{\tau^{(n)}\}_{n=1}^{N}$, where each trajectory is
$\tau^{(n)}=\{(I_t^{(n)},p_t^{(n)},a_t^{(n)})\}_{t=1}^{T_n}$.
Here, $I_t$ denotes an RGB observation, $p_t$ is the robot proprioceptive state,
and $a_t\in\mathbb{R}^{d_a}$ is the expert action.
At each control step, the policy receives an observation history
$o_t=(I_{t-H+1:t},p_{t-H+1:t})$ of length $H$
and predicts a future action sequence of horizon $L$.
The corresponding expert target is
$A_t^{*}=a_{t:t+L-1}\in\mathbb{R}^{L\times d_a}$. To capture the distribution of expert behaviors, we formulate the policy
as a conditional action generator.
An observation encoder $E$ maps $o_t$ to a condition
$c_t=E(o_t)$, and the generator produces an action sequence from Gaussian noise:
\begin{equation}
    \hat{A}_t=\pi_{\theta}(c_t,\epsilon),
    \qquad \epsilon\sim\mathcal{N}(0,I).
    \label{eq:policy}
\end{equation}
The objective is to learn the observation-conditioned expert action distribution
while generating each action sequence in a single forward pass of $\pi_{\theta}$.
\subsection{Generative Drifting Model}
Drifting Models~\cite{deng2026drifting} train a one-step generator
through training-time sample refinement.
Let $p$ denote the data distribution and $q_{\theta}$ the distribution
induced by $x=f_{\theta}(\epsilon)$, where $\epsilon\sim\mathcal{N}(0,I)$.
Sample interactions are weighted by a distance kernel
$k_{\tau}(x,y)=\exp(-\|x-y\|_2/\tau)$,
where $\tau>0$ is the kernel temperature controlling the interaction range.
A basic normalized attraction--repulsion construction takes the form
\begin{equation}
\begin{aligned}
    \mu_r^{\tau}(x)
    &= \frac{\mathbb{E}_{y\sim r}[k_{\tau}(x,y)y]}
    {\mathbb{E}_{y\sim r}[k_{\tau}(x,y)]},\\
    V_{p,q_{\theta}}^{\tau}(x)
    &= \mu_p^{\tau}(x)-\mu_{q_{\theta}}^{\tau}(x),
\end{aligned}
\label{eq:prelim_drifting_field}
\end{equation}
where $r\in\{p,q_{\theta}\}$.
The two terms encourage attraction toward data-supported regions
and repulsion among generated samples, balancing when $p=q_{\theta}$.
During training, the generator learns to match the detached
target $\bar{x}=\operatorname{sg}\!\left(x+V^\tau_{p,q_\theta}(x)\right)$,
where $\operatorname{sg}$ denotes stop-gradient.
However, a naive application to visuomotor learning can couple
actions across observations if candidates from different
observation conditions are allowed to interact. Even within
a single condition, inter-particle repulsion can influence
the drift of candidates close to the paired expert sequence.
These considerations motivate our observation-local drifting
formulation with distance-aware kernel gating.

%% file: chapters/method.tex
\section{Method}

\begin{figure*}[t]
    \centering
    \includegraphics[width=0.96\textwidth]{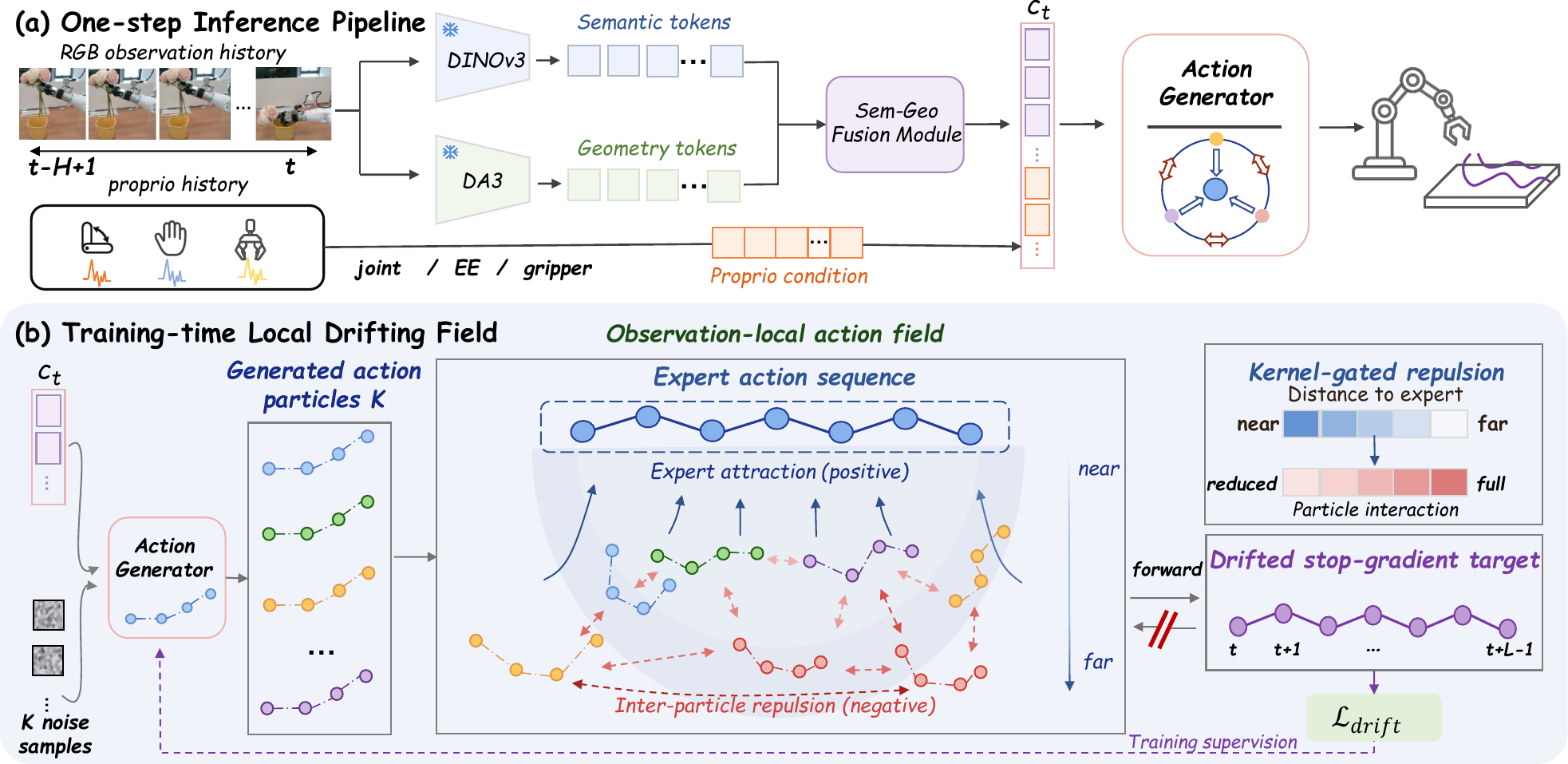}
    \vspace{-3pt}
    \caption{
(a) At inference, SGF fuses semantic and geometric features
from RGB observations. Conditioned on these features and
proprioceptive history, the generator predicts an action
sequence in one forward pass.
(b) During training, attraction toward the paired expert
sequence and gated repulsion among candidates under the
same observation condition shape the local drifting field.
The drifted sequences provide detached targets.}
    \label{fig:framework}
    \vspace{-15pt}
\end{figure*}
\subsection{Overview}
As illustrated in Fig.~\ref{fig:framework}, SG-Drift consists of two components: a Semantic-Geometric Fusion (SGF) module for visual conditioning and a Kernel-Gated Drifting Generator (KDG) for action generation.
Given an RGB observation history, SGF fuses semantic features from DINOv3 with geometric cues from Depth Anything 3, providing a visual representation that captures both object semantics and spatial structure.
The fused features are combined with the proprioceptive history to form the policy condition $c_t$.
During training, KDG maps independent Gaussian noise samples to candidate action sequences under the same condition. Attraction toward the paired expert sequence guides action refinement, while repulsion among candidates encourages diversity. A distance-aware gate downweights the repulsion kernels involving candidates close to the expert sequence. The resulting drifted sequences are detached and used as training targets for KDG. At inference, KDG generates an action sequence from $c_t$ and a single noise sample in one forward pass.

\subsection{Semantic-Geometric Fusion}
SGF enriches pretrained visual features with geometric information to construct the observation condition for action generation.
Given an RGB frame $I_t$, we extract semantic and geometric tokens from the final layers of two frozen backbones, DINOv3~\cite{simeoni2025dinov3} and DA3~\cite{lin2026depth}:
\begin{equation}
    S_t=F_{\mathrm{DINO}}(I_t), \qquad
    G_t=F_{\mathrm{DA3}}(I_t),
    \label{eq:sgf_features}
\end{equation}
where $S_t\in\mathbb{R}^{K_s\times d_s}$ and $G_t\in\mathbb{R}^{K_g\times d_g}$.
Here, $K_s$ and $K_g$ denote the token counts, and $d_s$ and $d_g$ are the corresponding feature dimensions.
The two representations provide complementary information: DINOv3 supplies semantic visual features, while DA3 contributes geometric cues learned from spatial reconstruction.

To integrate semantic and geometric priors, SGF uses
a pooled geometric descriptor to modulate semantic tokens
through channel-wise affine transformations.
The fusion process is formulated as
\begin{equation}
\begin{aligned}
    U_t &= P_s(S_t)+E_t,\\
    g_t &= \operatorname{MeanPool}\!\left(P_g(G_t)\right),\\
    [\gamma_t;\beta_t] &= M_g(g_t),\\
    \widetilde{S}_t
    &= \operatorname{LN}\!\left(
    U_t\odot(\mathbf{1}+\gamma_t)+\beta_t
    \right).
\end{aligned}
\label{eq:sgf_modulation}
\end{equation}
Here, $P_s$ and $P_g$ denote linear projections
followed by LayerNorm for semantic and geometric tokens,
respectively, and $E_t$ represents learnable positional
embeddings.
The mapping $M_g$ predicts channel-wise scale and shift
parameters $\gamma_t,\beta_t\in\mathbb{R}^{d}$,
which are broadcast across semantic tokens.
The operator $\odot$ denotes element-wise multiplication,
and $\operatorname{LN}$ denotes LayerNorm.
The modulated tokens are then mean-pooled and projected
into a frame-level visual feature $v_t$.

Combining these features with the proprioceptive history yields the policy condition:
\begin{equation}
\begin{aligned}
    v_t &= P_v\!\left(
    \operatorname{MeanPool}(\widetilde{S}_t)
    \right),\\
    c_t &= E_{\mathrm{hist}}
    \!\left(\{[v_\ell;p_\ell]\}_{\ell=t-H+1}^{t}\right).
\end{aligned}
\label{eq:sgf_condition}
\end{equation}
where $P_v$ is a learnable projection, $[\,\cdot\,;\,\cdot\,]$ denotes concatenation, and $E_{\mathrm{hist}}$ encodes the observation history.
The resulting \(c_t\) provides KDG with fused semantic-geometric visual features and proprioceptive information.
Both pretrained backbones remain frozen, while the fusion and conditioning modules are optimized jointly with the action generator.

\subsection{Kernel-Gated Drifting Generator}

Building on the vanilla drifting mechanism~\cite{deng2026drifting}, KDG constructs observation-local refinement targets using distance-aware gated kernels and row-column normalized interaction weights. In batch notation, $c_b$ and $A_b^*$ denote the condition and paired expert action sequence for sample $b$, corresponding to $c_t$ and $A_t^*$ defined above.

\subsubsection{Observation-local particles}

For each of $B$ observation conditions, KDG generates
$K\geq 2$ action particles:
\begin{equation}
    \epsilon_{b,i}\sim\mathcal{N}(0,I),\quad
    \hat A_{b,i}=\pi_\theta(c_b,\epsilon_{b,i}),
    \quad i=1,\ldots,K.
\end{equation}
Each particle $\hat A_{b,i}\in\mathbb{R}^{L\times d_a}$
represents a candidate future action sequence.
Particles under the same condition share the expert target
$A_b^*$, and their interactions are confined within
that condition.
All action sequences used in the following target
construction and loss are expressed in the normalized
action space. For distance computation, $d(\cdot,\cdot)$
denotes the Euclidean distance between flattened
action sequences.

To calibrate the interaction range to the current prediction errors,
we replace the mean pairwise distance used in native
drifting~\cite{deng2026drifting} with the median distance
between generated actions and their paired expert targets:
\begin{equation}
\begin{aligned}
    m &= \operatorname{median}_{b,i}
    d(\hat{A}_{b,i},A_b^*),\\
    \bar{d}(x,y) &=
    \frac{d(x,y)}{\max(m,\epsilon_m)}.
\end{aligned}
\label{eq:median_normalized_distance}
\end{equation}
Here, $\epsilon_m=10^{-6}$ is a lower bound
for numerical stability.
The resulting distance scale reflects how far the current
action predictions are from the expert demonstrations.

\subsubsection{\textbf{Distance-aware gated kernels}}

At temperature $\tau$, the expert-particle kernel is
\begin{equation}
    k^{+,\tau}_{b,i}
    =
    \exp\left(
    -\frac{\bar{d}(\hat{A}_{b,i},A_b^*)}{\tau}
    \right).
    \label{eq:distance_kernel}
\end{equation}
While expert attraction guides candidates toward the demonstrated action,
particle interactions must account for their proximity to this target.
We introduce a distance-aware gate:
\begin{equation}
    \alpha_{b,i}
    =
    \alpha_{\min}+(1-\alpha_{\min})
    \operatorname{clip}\left(
    \frac{\bar{d}(\hat{A}_{b,i},A_b^*)}{\rho_{\alpha}},
    0,1
    \right),
    \label{eq:expert_distance_gate}
\end{equation}
where $\alpha_{\min}$ controls the gate floor and
$\rho_{\alpha}$ determines its transition range.
The generated-particle kernel is then modulated as
\begin{equation}
    \tilde{k}_{b,ij}^{gg,\tau}
    =
    \sqrt{\alpha_{b,i}\alpha_{b,j}}
    \exp\left(
    -\frac{\bar{d}(\hat{A}_{b,i},\hat{A}_{b,j})}{\tau}
    \right),
    \quad i\neq j,
    \label{eq:gated_generated_kernel}
\end{equation}
with $\tilde{k}_{b,ii}^{gg,\tau}=0$ to exclude self-interaction.
This gate attenuates the interaction kernels involving near-target
particles before normalization, while recovering the ungated kernel
when both particles are sufficiently far from the expert trajectory.
The expert-particle kernel remains unchanged.
\subsubsection{W-normalized drifting field}

To combine expert attraction and generated-particle interactions,
we assemble the kernels into
\begin{equation}
    \mathcal{K}_{b,i,r}^{\tau}
    =
    \begin{cases}
    \tilde{k}_{b,ir}^{gg,\tau},
        & r\in\{1,\ldots,K\},\\
    k_{b,i}^{+,\tau},
        & r=+,
    \end{cases}
    \label{eq:gated_kernel_matrix}
\end{equation}
where $+$ indexes the paired expert target.
Then, we apply row-column normalization to obtain
\begingroup
\small
\begin{equation}
W_{b,i,r}^{\tau}
=
\frac{\mathcal{K}_{b,i,r}^{\tau}}
{\sqrt{
\max\left\{
\left(
\sum_{s\in\{1,\ldots,K,+\}}
\mathcal{K}_{b,i,s}^{\tau}
\right)
\left(
\sum_{\ell=1}^{K}
\mathcal{K}_{b,\ell,r}^{\tau}
\right),
\epsilon_W
\right\}
}}.
\label{eq:w_normalization}
\end{equation}
\endgroup
Here, $\epsilon_W$ provides a numerical lower bound.
The normalization accounts for both the kernel mass around each
generated particle and the mass received by each target
within the same observation condition.
The resulting coefficients define the local drifting direction:
\begin{equation}
    V_{b,i}^{\tau}
    =
    W_{b,i,+}^{\tau}
    \sum_{j=1}^{K}
    W_{b,i,j}^{\tau}
    \left(A_b^*-\hat{A}_{b,j}\right).
    \label{eq:w_normalized_drift}
\end{equation}

We compute the field over a temperature set $\mathcal{T}$
and directly average the resulting directions:
\begin{equation}
    V_{b,i}
    =
    \frac{1}{|\mathcal{T}|}
    \sum_{\tau\in\mathcal{T}}V_{b,i}^{\tau}.
    \label{eq:multi_temperature_drift}
\end{equation}
Unlike native drifting, we do not separately normalize
the magnitudes of the temperature-specific fields,
preserving their relative contributions to the refinement target.

\begin{algorithm}[t]
\caption{SG-Drift Target Construction}
\label{alg:drifting-target}
\footnotesize
\begin{algorithmic}[1]
\State \textbf{Input:} Normalized particles $\hat A$
and experts $A^*$, temperatures $\mathcal T$,
parameters $\alpha_{\min},\rho_\alpha,\lambda$
\State \textbf{Output:} Detached targets $\bar A$

\Statex $\triangleright$ Compute a shared distance scale
\State \textcolor{algblue}{$
m\gets\max\{
\operatorname{median}_{b,i}d(\hat A_{b,i},A_b^*),
\varepsilon_m\}$}

\For{$b=1,\ldots,B$}
    \State $\bar D_b\gets
    \operatorname{PairDist}
    (\hat A_b,[\hat A_b,A_b^*])/m$

    \Statex \hspace{\algorithmicindent}
    $\triangleright$ Regulate particle interactions
    \State \textcolor{algblue}{$\alpha_{b,i}\gets\alpha_{\min}
    +(1-\alpha_{\min})
    \operatorname{clip}
    (\bar D_{b,i,+}/\rho_\alpha,0,1)$}
   \For{$\tau\in\mathcal T$}
        \Statex \hspace{\algorithmicindent}
        $\triangleright$ Construct gated kernels
        \State \textcolor{algblue}{$
        \mathcal K_b^\tau
        \gets\operatorname{Kernel}(\bar D_b,\alpha_b,\tau)$}
        \Comment{Eqs.~\eqref{eq:distance_kernel},
        \eqref{eq:gated_generated_kernel}}
    
        \Statex \hspace{\algorithmicindent}
        $\triangleright$ Normalize weights and compute drift
        \State $V_b^\tau\gets
        \operatorname{Drift}
        \bigl(
        \operatorname{Normalize}(\mathcal K_b^\tau),
        \hat A_b,A_b^*
        \bigr)$
    \Comment{Eqs.~\eqref{eq:w_normalization},
        \eqref{eq:w_normalized_drift}}
    \EndFor

    \Statex \hspace{\algorithmicindent}
    $\triangleright$ Construct drifted targets
    \State \textcolor{algblue}{$
    V_b\gets|\mathcal T|^{-1}
    \sum_{\tau\in\mathcal T}V_b^\tau$}

    \State $\bar A_b\gets
    \operatorname{sg}(\hat A_b+\lambda V_b)$
\EndFor
\State \Return $\bar A$
\end{algorithmic}
\end{algorithm}

\subsection{Training Objective and One-Step Inference}
The drifting field provides a refinement direction for each generated
action sequence. We convert this direction into a detached supervision target,
$\bar{A}_{b,i}
=\operatorname{sg}(\hat{A}_{b,i}+\lambda V_{b,i})$,
where $\lambda$ controls the drift scale.
The policy is trained by minimizing the average prediction error:
\begin{equation}
    \mathcal{L}_{\mathrm{drift}}
    =
    \frac{1}{BK}
    \sum_{b=1}^{B}\sum_{i=1}^{K}
    \left\|
    \hat{A}_{b,i}-\bar{A}_{b,i}
    \right\|_F^2.
    \label{eq:drift_loss}
\end{equation}
With the targets detached, gradients through the generated particles
jointly update SGF, the condition encoder, and the action generator,
while the pretrained visual backbones remain frozen. Algorithm~\ref{alg:drifting-target} summarizes the construction
of the detached targets, including distance normalization,
kernel gating, and multi-temperature drift aggregation.
Here, $\operatorname{PairDist}$ computes distances from each
generated particle to the generated particles and paired expert sequence
under the same observation condition. At inference, the observation history is encoded into $c_t$,
and KDG directly predicts
$\hat{A}_t=\pi_{\theta}(c_t,\epsilon)$
from a Gaussian noise sample.
The drifting field is used only during training,
enabling 1-NFE action generation without iterative refinement at inference.

%% file: chapters/experiments.tex
\begin{figure}[t]
    \centering
    \includegraphics[width=0.95\linewidth]{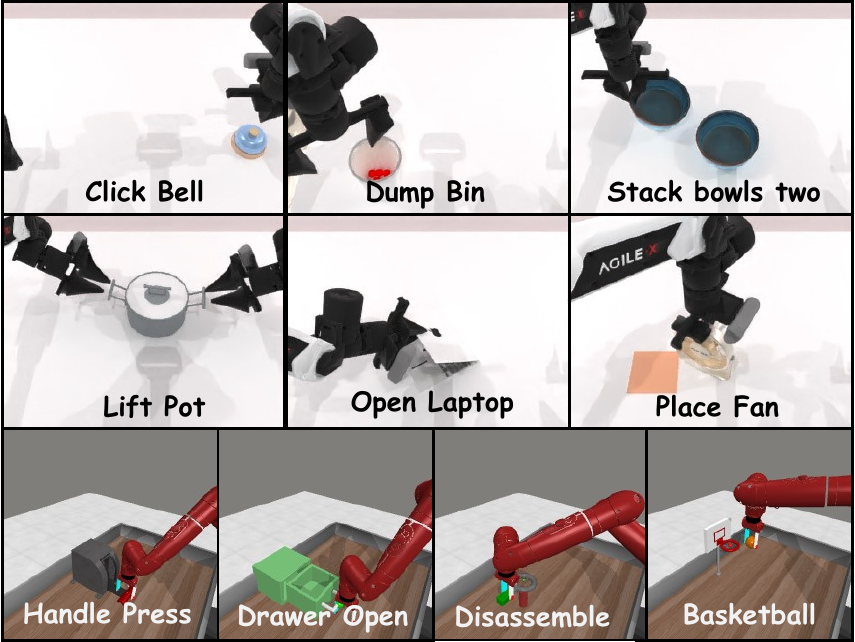}
    \vspace{-3pt}
    \caption{Visualizations of manipulation tasks from the RoboTwin~\cite{mu2025robotwin} and Meta-World~\cite{yu2020metaworld} benchmarks.
    }
    \label{fig:sim-task}
\end{figure}
\section{Simulation Experiments}
\label{sec:experiments}
\begin{figure*}[t]
    \centering
    \includegraphics[width=0.98\textwidth,trim=7pt 7pt 7pt 7pt,clip]{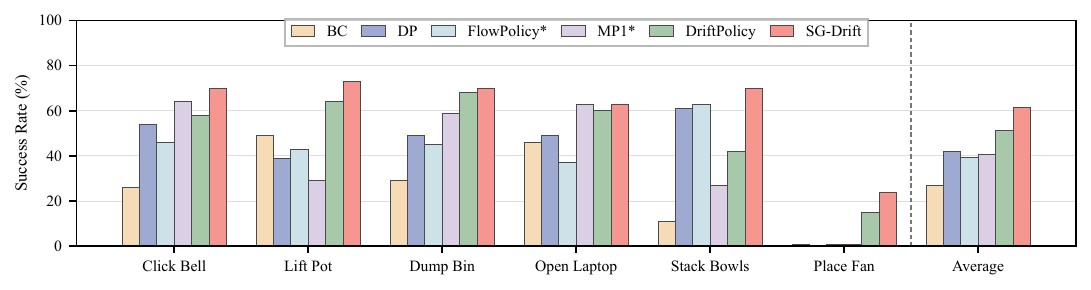}
    \vspace{-3pt}
    \caption{
   RoboTwin success rates across six tasks and their average. Results are the best of three evenly spaced checkpoints, each evaluated with 100 rollouts. DP uses 100 NFEs, FlowPolicy* uses 5, and MP1*, DriftPolicy, and SG-Drift use 1.
    }
    \label{fig:robotwin-main}
    \vspace{-3pt}
\end{figure*}
\input{tables/main_success_rate_tables}
\subsection{Benchmarks and Implementation Details}
\subsubsection{Simulation Benchmarks}
We evaluate SG-Drift on RoboTwin 2.0~\cite{mu2025robotwin} and Meta-World~\cite{yu2020metaworld}. 
RoboTwin covers diverse manipulation scenarios, including single-arm, dual-arm, multi-object, and placement tasks; we evaluate six tasks spanning these manipulation settings, with 50 demonstrations per task. 
Meta-World provides tabletop manipulation tasks; we evaluate four tasks covering drawer opening, handle pressing, basketball, and disassembly, with 10 demonstrations per task.
The visualization of all tasks is shown in Fig.~\ref{fig:sim-task}.
\subsubsection{Baselines}
 For the simulation experiments, we compare
SG-Drift with the following five baselines:
\begin{itemize}
    \item \textbf{Behavior Cloning (BC)}~\cite{Mandlekar2022WhatMatters}:
    A regression-based policy that directly predicts action
    sequences from observations.

    \item \textbf{Diffusion Policy (DP)}~\cite{chi2023diffusion}:
    A diffusion-based policy that generates action sequences
    through iterative denoising.

    \item \textbf{FlowPolicy*}~\cite{Zhang2025FlowPolicy}:
    A policy that learns a transport from noise to action
    sequences via consistency flow matching. It imposes
    consistency in the velocity field during training, enabling generation with fewer sampling steps.
    \item \textbf{MP1*}~\cite{sheng2025mp1}:
    A MeanFlow-based policy that predicts the average velocity over a time interval, enabling action sequences to be generated in a single forward pass without explicit numerical integration.
    
    \item \textbf{DriftPolicy}~\cite{deng2026drifting}:
    A baseline that combines SGF visual conditioning with the
    original drifting objective, using the expert action sequence
    paired with each observation as the positive sample.
    
\end{itemize}
To compare all policies under the same RGB input setting,
we replace the original point-cloud encoders in FlowPolicy
and MP1 with ResNet-18 image encoders while retaining their
respective action-generation designs. We denote these RGB
adaptations as FlowPolicy* and MP1*.
\subsubsection{Evaluation metrics}
We report task success rate as the primary 
metric, together with NFE and action-generation latency per action chunk.
On RoboTwin, for every method, we evaluate three evenly spaced checkpoints across its training schedule, using 100 rollouts per checkpoint.
On Meta-World, we run three training seeds and evaluate each checkpoint with 20 episodes during training. For each seed, we average the top-5 checkpoint success rates. We then report the mean and standard deviation over these per-seed averages.
\input{tables/hyperparameters}
\subsubsection{Implementation Details}
We train BC, DP, FlowPolicy*, and MP1* for 600 epochs on
RoboTwin and 1000 epochs on Meta-World.  We otherwise follow their original training configurations, with the RGB encoder adaptations described above.
For all SGF-based methods, we freeze DINOv3~\cite{simeoni2025dinov3}
and DA3~\cite{lin2026depth}. We precompute their visual
tokens and reuse them throughout policy training. Since we
optimize only the SGF fusion module, the condition encoder,
and the action generator, we use shorter training schedules
of 300 epochs on RoboTwin and 100 epochs on Meta-World.
We train the models on NVIDIA RTX~4080 GPUs.
Table~\ref{tab:hyperparameters} summarizes the default training
hyperparameters for SG-Drift.
\input{tables/head_latency}
\subsection{Performance Comparison}
\subsubsection{Comparisons on Success Rate}
Fig.~\ref{fig:robotwin-main} and Table~\ref{tab:metaworld-main}
compare task success rates on RoboTwin and Meta-World.
On RoboTwin, SG-Drift achieves an average success rate of
61.67\%, exceeding DriftPolicy by 10.50 percentage points.
It leads on five tasks and ties for first on \textit{Open Laptop}.
On \textit{Place Fan}, where success rates are low across
methods, SG-Drift reaches 24\%, compared with 15\% for
DriftPolicy.
On Meta-World, SG-Drift leads on all four tasks and averages
70.42\%, 7.83 percentage points ahead of MP1*. The gap is
10.67 percentage points on \textit{Basketball}, where SG-Drift
achieves 86.67\% and MP1* achieves 76.00\%.
To assess the effect of the drifting modifications, we compare
SG-Drift with DriftPolicy using the same SGF visual conditioner,
action generator architecture, and training budget. SG-Drift
improves success rates on every evaluated task and raises the
Meta-World average by 9.50 percentage points. For example,
on \textit{Drawer Open}, the success rate rises from 58.33\%
with DriftPolicy to 72.33\% with SG-Drift.
The improvements are observed on both tasks with relatively
high baseline success rates, such as \textit{Handle Press},
and more challenging tasks, such as \textit{Disassemble}.
This controlled comparison further supports the benefits
of the proposed drifting modifications under matched
visual conditioning and inference costs.
Overall, SG-Drift outperforms all evaluated baselines in
average success rate on both benchmarks while using one
network evaluation per action chunk.
\subsubsection{Action generation latency}
We evaluate action-generation latency on RoboTwin using
an RTX 4080 with FP32 precision and a batch size of 1.
The measurement covers the generation of a complete action
chunk from the encoded policy condition, including all
sampling steps.
For each method, we perform 20 consecutive calls under
a fixed observation condition and report the mean and sample
standard deviation of the middle ten measurements.
As shown in Table~\ref{tab:head_latency}, SG-Drift generates
an action chunk in 2.197\,ms with a single network evaluation,
achieving the lowest latency among the evaluated methods.
In comparison, MP1* requires 2.473\,ms, while FlowPolicy*
and DP take 11.698\,ms and 222.056\,ms, respectively.
\input{tables/visual_ablation_table}
\begin{figure}[t]
    \centering
    \includegraphics[width=\linewidth]{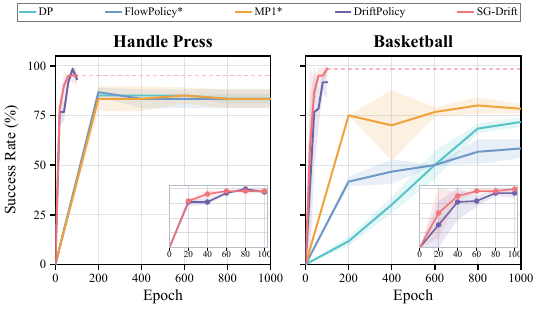}
    \vspace{-15pt}
    \caption{Learning curves on two representative Meta-World tasks. Shaded bands indicate standard deviation across three seeds; dashed lines mark the best evaluated SG-Drift success rates, and insets show the first 100 training epochs of SG-Drift and DriftPolicy.
    }
    \label{fig:learning-curves}
    \vspace{-3pt}
\end{figure}
\subsubsection{Training dynamics}
Fig.~\ref{fig:learning-curves} compares the learning curves on
two representative Meta-World tasks. By epoch 60, SG-Drift
reaches a mean success rate of 95.00\% on both
\emph{Handle Press} and \emph{Basketball}, exceeding the final
success rates of DP, FlowPolicy*, and MP1* after 1000 epochs.
SG-Drift maintains this level on \emph{Handle Press} through
epoch 100 and continues to improve on \emph{Basketball},
reaching 98.33\%. These results show that SG-Drift achieves
higher success rates on both tasks within a substantially
shorter training schedule.

The insets compare SG-Drift and DriftPolicy over the first
100 epochs. The two methods perform similarly toward the end
of training on \emph{Handle Press}, whereas SG-Drift pulls ahead
earlier on \emph{Basketball}, leading by 16.67 percentage points
at epoch 60. SG-Drift also finishes with higher mean success
rates on both tasks, demonstrating improved policy learning
under the same visual conditioning and training budget.
\subsubsection{Qualitative comparison}
\begin{figure}[t]
    \centering
    \includegraphics[width=1\linewidth]{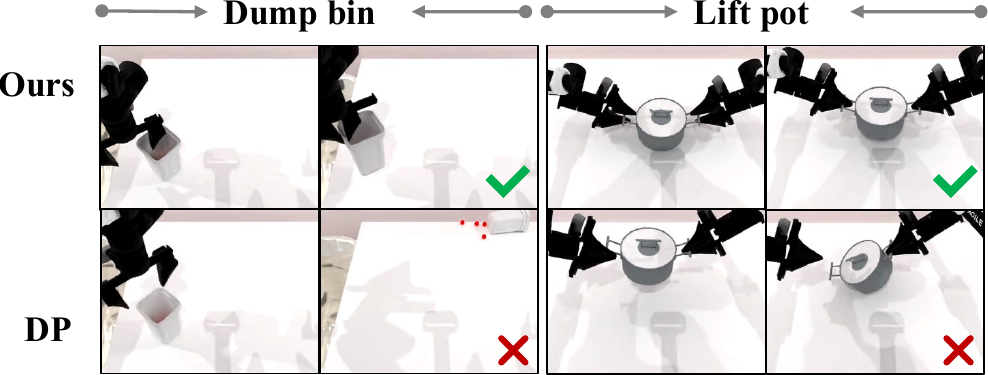}
    \caption{Qualitative RoboTwin rollouts comparing DP and SG-Drift on the same \emph{Dump Bin} and \emph{Lift Pot} task instances.
    }
    \label{fig:qualitative}
    \vspace{-3pt}
\end{figure}

Fig.~\ref{fig:qualitative} shows representative RoboTwin rollout comparisons on \emph{Dump Bin} and \emph{Lift Pot}. 
In \emph{Dump Bin}, the selected frames show that SG-Drift maintains stable gripper-bin engagement during the transition from contact to transport, while DP fails to secure the bin and tips it over during grasping.
In the final two \emph{Lift Pot} frames, SG-Drift maintains more balanced handle contact and keeps the pot upright, while DP tilts the pot after lifting. 
These examples suggest that SG-Drift yields more stable contact and object-pose control during manipulation.
\input{tables/action_head_ablation_table}
\subsection{Ablation Studies}
We conduct ablation studies on some representative 
tasks to examine the roles of visual conditioning and action
generation in SG-Drift. We first compare SGF with DINOv3 and
DA3 used separately while keeping the action generation design
fixed. We then compare action generators under the
same SGF conditioning. Finally, we assess the effect
of the gate by disabling it on four RoboTwin tasks and examine
how its parameters affect performance on \emph{Basketball}
in Meta-World.

\label{sec:ablation}
\begin{figure*}[t]
    \centering
    \includegraphics[width=0.96\textwidth]{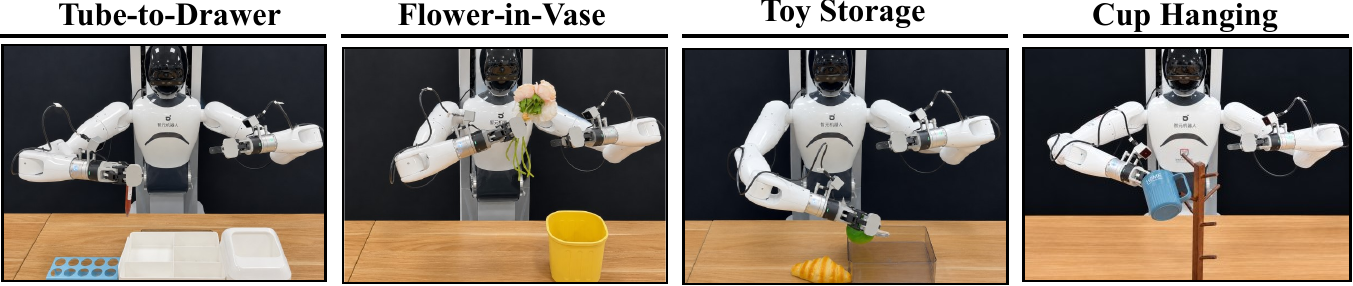}
    \caption{Overview of four real-world manipulation tasks involving single-arm and bimanual operations.}
    \label{fig:real_ow}
    \vspace{-10pt}
\end{figure*}
\subsubsection{Semantic-geometric visual conditioning}
Table~\ref{tab:visual-ablation} compares SGF with DINO-only
and DA3-only conditioning under the same drifting
action-generation design.
The relative performance of the two individual backbones
varies across tasks: DA3-only performs better on \emph{Lift Pot} and
\emph{Laptop}, whereas DINO-only performs better on Basketball
and Disassemble.
This reversal indicates that neither visual prior is
uniformly preferable across the evaluated tasks.
SGF achieves the highest mean success rate on all four
tasks, improving over both single-backbone alternatives.
Overall, these results demonstrate the effectiveness of SGF
in integrating complementary semantic and geometric
priors to improve visual conditioning across different
manipulation tasks.
\subsubsection{Action-generation design}
Table~\ref{tab:action-head-ablation} isolates the action-generation design by holding SGF visual conditioning fixed.
In this ablation, Diffusion provides an iterative reference, using 100 NFEs on RoboTwin and 10 NFEs on Meta-World, while Flow Matching~\cite{lipman2023flow}, Consistency Flow~\cite{Zhang2025FlowPolicy}, Native Drifting~\cite{deng2026drifting} and SG-Drift generate actions in one step during inference.
Among the one-step generators, SG-Drift achieves the highest mean success rate on three
of the four evaluated tasks. The advantage is particularly pronounced on Basketball, where SG-Drift exceeds Flow Matching and Consistency Flow by 35.00 and 28.00 percentage points, respectively. These gains are obtained under shared SGF conditioning and the same number of network evaluations, supporting the effectiveness of the proposed drifting formulation in improving action learning without additional inference steps. These results suggest that the adapted drifting formulation provides a favorable performance-efficiency trade-off for one-step action generation.
\begin{figure}[t!]
    \centering
    \includegraphics[width=0.96\linewidth]{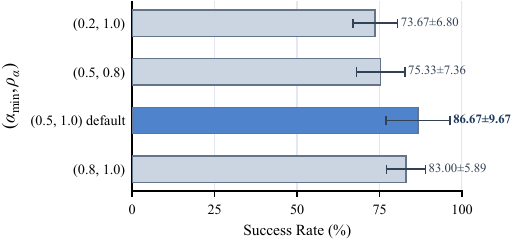}
    \vspace{-4pt}
    \caption{Sensitivity to gate parameters $\alpha_{\min}$ and $\rho_\alpha$ on \emph{Basketball}.}
    \label{fig:gate-hparam-sensitivity}
    \vspace{-4pt}
\end{figure}
\begin{figure}[t!]
    \centering
    \includegraphics[width=0.96\linewidth]{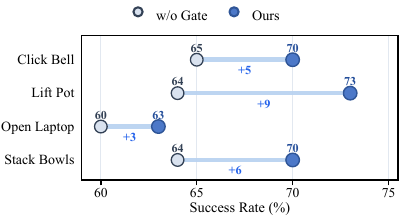}
    \vspace{-3pt}
    \caption{
    Ablation of the distance-aware kernel gate
on four tasks.
    }
    \label{fig:kgate-ablation}
    \vspace{-3pt}
\end{figure}
\subsubsection{Gate hyperparameter sensitivity}
Fig.~\ref{fig:gate-hparam-sensitivity} varies the gate parameters $\alpha_{\min}$ and $\rho_{\alpha}$ in Eq.~\eqref{eq:expert_distance_gate} on the Meta-World \emph{basketball} task over three seeds. These parameters control the degree of kernel attenuation near the expert target and the distance range over which it is applied, respectively.
The default setting $(\alpha_{\min},\rho_{\alpha})=(0.5,1.0)$ achieves the highest observed mean success rate of $86.67\%\pm9.67\%$.  With $\rho_\alpha$ fixed, both stronger attenuation ($\alpha_{\min}=0.2$) and weaker attenuation ($\alpha_{\min}=0.8$) reduce the mean success rate.
This pattern favors moderate attenuation rather than
stronger suppression of particle interactions.
Reducing $\rho_\alpha$ to $0.8$ also lowers performance,
indicating that restricting the adjustment to a narrower
range around the expert target is less effective in
this setting.
Together, these results indicate that the default gate provides a suitable balance in the evaluated setting.
\subsubsection{Distance-aware kernel gate}
Fig.~\ref{fig:kgate-ablation} evaluates the distance-aware gate  on four RoboTwin tasks using the same protocol as Fig.~\ref{fig:robotwin-main}.  
Both variants share the same visual conditioner, action
generator, and drifting formulation, differing only in
whether expert-distance gating is applied to the
interaction kernels.
The gate improves the average success rate from 63.25\% to 69.0\%,
with gains on all four tasks and the largest improvement of 9 percentage points on \emph{Lift pot}. These consistent improvements across the evaluated tasks support the effectiveness of distance-aware gating in different manipulation settings. By adjusting particle interaction kernels according to their proximity to the expert target, the gate provides distance-dependent regulation during training rather than uniformly attenuating all interactions. Since gating is applied only during training-target construction, these gains are achieved without additional inference-time computation.

%% file: tables/main_success_rate_tables.tex
\definecolor{bestblue}{HTML}{CCF2F5}
\definecolor{stdgray}{HTML}{777777}
\newcommand{\std}[1]{\textcolor{stdgray}{\scriptsize{$\pm #1$}}}

\begin{table*}[t]
\centering
\vspace{-5pt}
\caption{Meta-World success rates (\%) over three seeds
(mean $\pm$ std.). NFE denotes the number of
function evaluations; $^\ast$ denotes RGB-input
adaptations.}
\label{tab:metaworld-main}
\footnotesize
\setlength{\tabcolsep}{0pt}
\begin{tabular}{@{}
>{\raggedright\arraybackslash}p{0.20\textwidth}
>{\centering\arraybackslash}p{0.06\textwidth}
*{5}{>{\centering\arraybackslash}p{0.148\textwidth}}
@{}}
\toprule
Method & NFE & DrawerOpen & HandlePress & Basketball & Disassemble & Avg. \\
\midrule
BC~\cite{Mandlekar2022WhatMatters}
& --
& $65.33$ \std{1.70}
& $78.67$ \std{1.25}
& $49.33$ \std{4.92}
& $18.00$ \std{4.55}
& $52.83$ \std{0.82} \\

DP~\cite{chi2023diffusion}
& 10
& $64.67$ \std{1.25}
& $84.33$ \std{0.94}
& $46.33$ \std{2.05}
& $31.67$ \std{6.65}
& $56.75$ \std{1.59} \\

FlowPolicy$^\ast$~\cite{Zhang2025FlowPolicy}
& 5
& $59.00$ \std{0.82}
& $84.00$ \std{4.24}
& $50.67$ \std{2.62}
& $26.67$ \std{4.78}
& $55.09$ \std{0.62} \\

MP1$^\ast$~\cite{sheng2025mp1}
& 1
& $63.67$ \std{4.99}
& $83.67$ \std{4.92}
& $76.00$ \std{3.27}
& $27.00$ \std{7.35}
& $62.59$ \std{2.44} \\

DriftPolicy~\cite{deng2026drifting}
& 1
& $58.33$ \std{1.25}
& $87.33$ \std{2.05}
& $75.33$ \std{13.42}
& $22.67$ \std{6.18}
& $60.92$ \std{5.21} \\

\midrule
SG-Drift
& 1
& \cellcolor{bestblue}$\mathbf{72.33}$ \std{3.09}
& \cellcolor{bestblue}$\mathbf{90.67}$ \std{1.70}
& \cellcolor{bestblue}$\mathbf{86.67}$ \std{9.67}
& \cellcolor{bestblue}$\mathbf{32.00}$ \std{7.87}
& \cellcolor{bestblue}$\mathbf{70.42}$ \std{3.27} \\
\bottomrule
\end{tabular}
\end{table*}

%% file: tables/hyperparameters.tex
\begin{table}[t]
\centering
\vspace{-15pt}
\caption{Default training settings of SG-Drift.}
\vspace{-2pt}
\label{tab:hyperparameters}
\small
\setlength{\tabcolsep}{0pt}
\renewcommand{\arraystretch}{1.0}
\begin{tabular}{@{}
>{\raggedright\arraybackslash}p{0.60\columnwidth}
>{\centering\arraybackslash}p{0.40\columnwidth}
@{}}
\toprule
\textbf{Hyperparameter} & \textbf{Default value} \\
\midrule
Optimizer & AdamW \\
Learning rate & $3\times10^{-4}$ \\
Batch size & $32$ \\
Observation horizon $H$ & $3$ \\
Prediction horizon $L$ & $8$ \\
Execution horizon & $6$ \\
Weight decay & $10^{-6}$ \\
Learning rate schedule & Cosine decay \\
Particles per condition $K$ & $32$ \\
Gate floor $\alpha_{\min}$ & $0.5$ \\
Gate transition scale $\rho_\alpha$ & $1.0$ \\
Drift scale $\lambda$ & $50$ \\
Temperature set $\mathcal T$
& $\{0.5,1,2\}$ \\
\bottomrule
\end{tabular}
\vspace{-3pt}
\end{table}

%% file: tables/head_latency.tex
\begin{table}[t]
\vspace{-15pt}
\centering
\caption{
   Generation latency comparison
    on RoboTwin~\cite{mu2025robotwin} benchmark.
}
\label{tab:head_latency}
\footnotesize
\setlength{\tabcolsep}{0pt}
\begin{tabular}{@{}
>{\raggedright\arraybackslash}p{0.42\columnwidth}
>{\centering\arraybackslash}p{0.16\columnwidth}
>{\centering\arraybackslash}p{0.42\columnwidth}
@{}}
\toprule
\textbf{Method}
& \textbf{NFE}
& \textbf{Head latency (ms/chunk)} \\
\midrule

DP
& 100
& $222.056$ \std{1.006} \\

FlowPolicy$^\ast$
& 5
& $11.698$ \std{0.273} \\

MP1$^\ast$
& 1
& $2.473$ \std{0.025} \\

\midrule
\textbf{SG-Drift}
& 1
& $\cellcolor{bestblue}\textbf{2.197}$ \std{0.052} \\

\bottomrule
\end{tabular}
\vspace{-5pt}
\end{table}

%% file: tables/visual_ablation_table.tex
\begin{table}[t]
\centering
\caption{
Visual conditioning ablation(\%). 
}
\label{tab:visual-ablation}
\footnotesize
\setlength{\tabcolsep}{0.6pt}
\begin{tabular}{@{}lcccc@{}}
\toprule
& \multicolumn{2}{c}{RoboTwin} & \multicolumn{2}{c}{Meta-World} \\
\cmidrule(lr){2-3} \cmidrule(lr){4-5}
\textbf{Visual condition} & Lift Pot & Laptop & Basketball & Disassemble \\
\midrule
DINO-only & $57.67$ \std{4.50} & $59.00$ \std{4.58} & $77.00$ \std{5.10} & $27.33$ \std{2.49} \\
DA3-only & $64.33$ \std{1.70} & $63.67$ \std{4.16} & $37.33$ \std{11.81} & $8.67$ \std{1.70} \\
\textbf{SGF (Ours) } & \cellcolor{bestblue}$\mathbf{66.00}$ \std{5.35} & \cellcolor{bestblue}$\mathbf{64.33}$ \std{1.53} & \cellcolor{bestblue}$\mathbf{86.67}$ \std{9.67} & \cellcolor{bestblue}$\mathbf{32.00}$ \std{7.87} \\
\bottomrule
\end{tabular}
\vspace{-2pt}
\end{table}

%% file: tables/action_head_ablation_table.tex
\begin{table}[t]
\vspace{-5pt}
\centering
\caption{
   Action-head ablation with fixed SGF visual conditioning (\%).
}
\label{tab:action-head-ablation}
\footnotesize
\setlength{\tabcolsep}{0.6pt}
\begin{tabular}{@{}lcccc@{}}
\toprule
& \multicolumn{2}{c}{RoboTwin} 
& \multicolumn{2}{c}{Meta-World} \\
\cmidrule(lr){2-3} \cmidrule(lr){4-5}
\textbf{Action head} & Lift Pot & Laptop & Basketball & Disassemble \\
\midrule
Diffusion & \cellcolor{bestblue}$\mathbf{74.33}$ \std{3.86} & $63.00$ \std{1.00} & $13.33$ \std{1.25} & $22.67$ \std{3.40} \\
Flow Matching & $66.00$ \std{1.41} & $55.67$ \std{3.51} & $51.67$ \std{14.66} & $28.00$ \std{5.89} \\
Consistency Flow & $46.00$ \std{2.00} & $62.67$ \std{3.06} & $58.67$ \std{20.24} & $18.67$ \std{4.71} \\
\shortstack[l]{Native Drifting} & $67.67$ \std{3.51} & $60.33$ \std{3.86} & $75.33$ \std{13.42} & $22.67$ \std{6.18} \\
\textbf{Drifting (Ours) } & $66.00$ \std{5.35} & \cellcolor{bestblue}$\mathbf{64.33}$ \std{1.53} & \cellcolor{bestblue}$\mathbf{86.67}$ \std{9.67} & \cellcolor{bestblue}$\mathbf{32.00}$ \std{7.87} \\
\bottomrule
\end{tabular}
\vspace{-2pt}
\end{table}

%% file: chapters/real_world.tex
\input{tables/realworld_table}
\section{Real-World Experiments}
\label{sec:real-experiments}
\definecolor{bimanualblue}{HTML}{4B6F9F}
\definecolor{singlegreen}{HTML}{16A34A}
\newcommand{\bimanualtag}{\textcolor{bimanualblue}{\textbf{[Bimanual]}}}
\newcommand{\singletag}{{\textbf{[Single]}}}
\newcommand{\longhorizontag}{{\textbf{[Long-horizon]}}}
\subsubsection{Experimental details}
We conduct real-world experiments on an AgiBot G01 robot
equipped with a head-mounted Intel RealSense D457 camera.
For each task, we collect 50 teleoperated demonstrations
and downsample them to 15~Hz for policy training.
After training, we deploy the policies through ROS2.
At each planning step, the policy receives the three most
recent RGB observations and their corresponding
proprioceptive states. Each state contains 14 arm joint
positions and two gripper feedback values. The policy
predicts eight actions, each specifying absolute targets
for the 14 arm joints and commands for both grippers.
We execute the first six actions at 15~Hz before replanning
from updated observations.
We compare SG-Drift with MP1* and FlowPolicy* using the same
observation and action interfaces. Each method is evaluated
over 25 trials per task, with randomized initial object
poses and a fixed initial arm configuration.

\subsubsection{Task setup}
We evaluate four tabletop manipulation tasks covering
single-arm and bimanual operation, as illustrated in Fig.~\ref{fig:real_ow}. The tasks involve
grasping and placement, insertion, hanging, and sequential
manipulation of multiple objects. Beyond the initial grasp,
they require the robot to maintain a stable grasp during
transport, align objects for insertion or hanging, or
transition between successive manipulation stages.
\begin{itemize}
    \item \textbf{Task \#1 Tube-to-Drawer} \bimanualtag{} \longhorizontag{}:
    The left robot arm places a red test tube from the rack into the
open drawer; then the right arm closes the drawer.

    \item \textbf{Task \#2 Flower-in-Vase} \singletag{}:
    The right robot arm holds the flower stem steady, aligns the stem with the
vase opening, and inserts it before releasing the flower.

    \item \textbf{Task \#3 Toy Storage} \singletag{} \longhorizontag{}:
    Use the right arm to pick up the orange toy and the bread toy
    in sequence and place both in the storage box on the table.

    \item \textbf{Task \#4 Cup Hanging} \singletag{}:
    The right arm hangs the cup by its handle so it remains
suspended after release.
\end{itemize}

\begin{figure}[!h]
    \centering
    \includegraphics[width=0.90\linewidth]{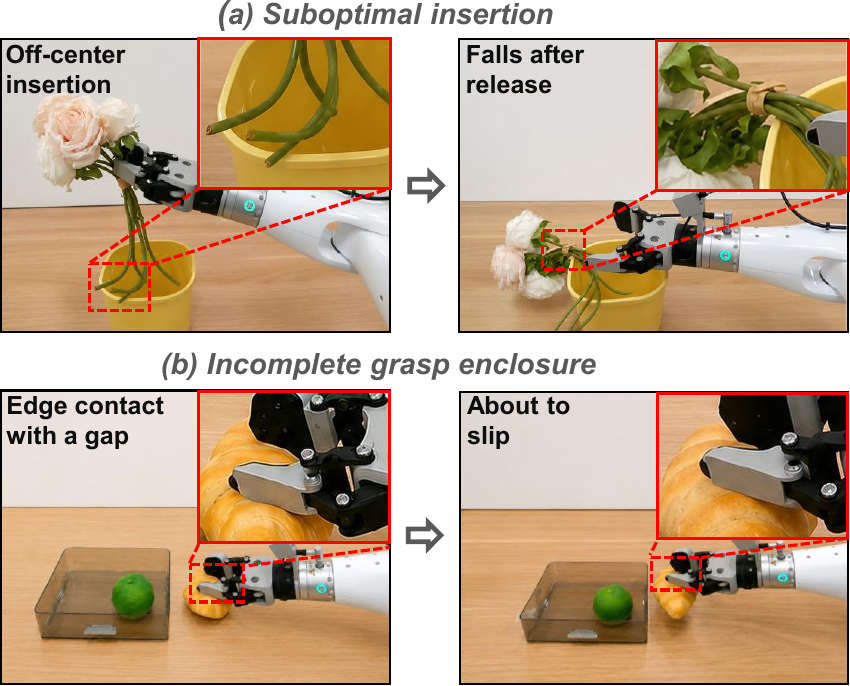}
    \vspace{-5pt}
    \caption{(a) suboptimal insertion with limited support,
causing the flower to fall after release;
(b) incomplete grasp enclosure of a compliant object,
preventing stable lifting and subsequent placement.}
    \vspace{-5pt}
    \label{fig:real-world-failure}
\end{figure}
\subsubsection{Performance Comparison}
Table~\ref{tab:real-world-results} reports real-world
manipulation performance over 25 trials per task.
SG-Drift achieves the highest mean full-task success rate
of 64.0\%, compared with 45.0\% for MP1* and 31.0\%
for FlowPolicy*.
On \emph{Tube-to-Drawer}, it completes the entire task
in 16/25 trials, compared with 8/25 for both baselines.
Although FlowPolicy* achieves more successful initial grasps (21/25 versus 19/25), its completion count drops to 14/25 at placement and 8/25 at drawer closure. In contrast, SG-Drift completes placement in all 19 trials with
successful grasping and subsequently closes the drawer
in 16 trials, suggesting more consistent progression through successive stages.
On \emph{Cup Hanging}, SG-Drift achieves 20/25 successful trials, compared with 10/25 for MP1* and 8/25 for FlowPolicy*. While all three methods achieve relatively high grasp completion rates, their differences become more pronounced at the hanging stage. A skewed grasp can leave the cup handle misaligned with the hook, preventing successful hanging.
On \emph{Toy Storage}, SG-Drift completes both placements in 15/25 trials, matching MP1* and outperforming FlowPolicy* (5/25). FlowPolicy* shows a substantial drop from the orange stage (18/25) to the subsequent bread stage (5/25). In unsuccessful rollouts, it sometimes fails to establish a grasp on the bread, while insufficient gripper closure or partial contact can cause the object to slip during lifting. These observations suggest that FlowPolicy* struggles with reliable manipulation of the second object. On \emph{Flower-in-Vase}, the improvement is more modest:
SG-Drift completes 13/25 insertions, compared with 12/25
for MP1* and 10/25 for FlowPolicy*. The gap between grasp and insertion success indicates that precise insertion remains challenging.
Overall, these results suggest that SG-Drift more reliably carries successful grasps through subsequent manipulation stages, although the improvements vary across tasks.
\subsubsection{Failure analysis and limitations}
Fig.~\ref{fig:real-world-failure} illustrates two representative failure cases observed during real-world evaluation. \textbf{(a) Suboptimal insertion.}
In \emph{Flower-in-Vase}, the predicted insertion trajectory results in a shallow or off-center placement, causing the stem to be supported mainly by the vase rim rather than being properly positioned inside the vase. Due to the limited support region and the compliance of the stem, the flower becomes unstable after release. \textbf{(b) Incomplete grasp enclosure.}
In \emph{Toy Storage}, the predicted grasp pose leads to partial enclosure of the compliant bread toy, with the gripper contacting mainly its edge rather than forming a stable grasp configuration. The resulting small contact area and object deformation prevent reliable lifting. These failure cases indicate that, although SG-Drift achieves strong overall performance, challenging contact-rich manipulation scenarios remain sensitive to precise trajectory execution and object interaction dynamics. Moreover, RGB and proprioceptive observations do not directly provide contact-force information, making it difficult to assess grasp stability or insertion quality from visual feedback alone.

%% file: tables/realworld_table.tex
\definecolor{avggray}{HTML}{F2F2F2}
\begin{table*}[!t]
    \centering
    \caption{Stage completion and task success over 25 trials per task. Final-stage counts indicate task success; Avg. denotes the mean task success rate.}
    \vspace{-5pt}
    \label{tab:real-world-results}
    \small
    \setlength{\tabcolsep}{0pt}
    \renewcommand{\arraystretch}{1.12}
    \begin{tabular}{@{}
        >{\raggedright\arraybackslash}p{0.14\textwidth}
        *{9}{>{\centering\arraybackslash}p{0.085\textwidth}}
        >{\centering\arraybackslash}p{0.095\textwidth}
        @{}}
        \toprule
        & \multicolumn{3}{c}{Tube-to-Drawer}
        & \multicolumn{2}{c}{Flower-in-Vase}
        & \multicolumn{2}{c}{Toy Storage}
        & \multicolumn{2}{c}{Cup Hanging} & \\
        \cmidrule(lr){2-4} \cmidrule(lr){5-6} \cmidrule(lr){7-8} \cmidrule(lr){9-10}
        Method & Grasp & Place & Close & Grasp & Insert & Orange & Bread & Grasp & Hang & \cellcolor{bestblue}Avg. (\%)\\
        \midrule
        MP1* & 11/25 & 11/25 & 8/25 & 20/25 & 12/25 & 19/25 & \textbf{15/25} & 20/25 & 10/25 & \cellcolor{bestblue}45.0 \\
        FlowPolicy* & \textbf{21/25} & 14/25 & 8/25 & 20/25 & 10/25 & 18/25 & 5/25 & 21/25 & 8/25 & \cellcolor{bestblue}31.0 \\
        SG-Drift & 19/25 & \textbf{19/25} & \textbf{16/25} & \textbf{21/25} & \textbf{13/25} & \textbf{21/25} & \textbf{15/25} & \textbf{24/25} & \textbf{20/25} & \cellcolor{bestblue}\textbf{64.0} \\
        \bottomrule
    \end{tabular}
    \vspace{-10pt}
\end{table*}

%% file: chapters/conclusion.tex
\section{Conclusion}
We presented SG-Drift, 
a one-step visuomotor imitation learning framework that combines SGF-based visual conditioning with training-time drifting. SG-Drift builds semantic-geometric policy conditions and trains an observation-local kernel-gated drifting generator with detached drift targets, 
enabling one-pass action generation at inference. 
Experiments on RoboTwin, Meta-World, and AgiBot G01, together with ablations, 
validate the effectiveness of the proposed components. In the future, we would like to explore stronger closed-loop recovery and contact-aware control to improve robustness during real-world execution.